\documentclass[conference,letterpaper]{IEEEtran}
\usepackage[T1]{fontenc}
\usepackage{cite}
\usepackage{amsmath,amssymb}
\usepackage{graphicx,booktabs,array}
\usepackage{algorithm,algpseudocode}
\usepackage{url}
\usepackage[hidelinks]{hyperref}
\usepackage{microtype}
\usepackage{etoolbox}
\usepackage{balance}
\hypersetup{pdftitle={SkewGuard: Lineage-Guided Localization of Silent Feature Inconsistencies in Forecasting Pipelines},pdfauthor={Lu Yi, Kainan Zhou, Chuhong Xu, Hang Xiao, Janet Sung, Zhaoyi Li}}
\newcommand{\SGWork}{13.33}
\newcommand{\LTWork}{16.17}
\newcommand{\TWork}{17.17}
\newcommand{\FullWork}{11.00}
\newcommand{\WorkReduction}{17.5}
\newcommand{\sg}{\textsc{SkewGuard}}
\newcommand{\nodes}{\mathcal{V}}
\newcommand{\anom}{\mathcal{A}}
\newcommand{\desc}{\mathcal{D}}
\newcommand{\close}{\operatorname{close}}
\newcommand{\tail}[1]{#1}
\makeatletter
\def\section{\@startsection{section}{1}{\z@}{1.5ex}{0.7ex}{\normalfont\normalsize\centering\scshape}}
\def\subsection{\@startsection{subsection}{2}{\z@}{1.5ex}{0.7ex}{\normalfont\normalsize\itshape}}
\def\@IEEENORMtitlevspace{0.7\baselineskip}
\def\@IEEEMINtitlevspace{0.5\baselineskip}
\def\@IEEEaftertitletext{\vspace{-20pt}}
\makeatother
\newcommand{\authorname}[1]{\makebox[0.30\textwidth][c]{#1}}
\makeatletter
\newcommand{\linebreakand}{%
  \end{@IEEEauthorhalign}\hfill\mbox{}\par\vspace{0.4em}%
  \mbox{}\hfill\begin{@IEEEauthorhalign}%
}
\makeatother
\begin{document}
\title{SkewGuard: Lineage-Guided Localization of Silent Feature Inconsistencies in Forecasting Pipelines}
\author{
\IEEEauthorblockN{\authorname{Lu Yi}}
\IEEEauthorblockA{Google LLC\\
Mountain View, CA, USA\\
annabelyi@google.com}
\and
\IEEEauthorblockN{\authorname{Kainan Zhou}}
\IEEEauthorblockA{Google LLC\\
Mountain View, CA, USA\\
zhoumark@google.com}
\and
\IEEEauthorblockN{\authorname{Chuhong Xu}}
\IEEEauthorblockA{Sony Corporation of America\\
San Jose, CA, USA\\
chuhong.xu@sony.com}
\linebreakand
\IEEEauthorblockN{\authorname{Hang Xiao}}
\IEEEauthorblockA{Fortinet, Inc.\\
Sunnyvale, CA, USA\\
xhang@fortinet.com}
\and
\IEEEauthorblockN{\authorname{Janet Sung}}
\IEEEauthorblockA{Google LLC\\
Mountain View, USA\\
janetsung@google.com}
\and
\IEEEauthorblockN{\authorname{Zhaoyi Li}}
\IEEEauthorblockA{Intuit Inc.\\
Mountain View, USA\\
zhaoyi\_li@intuit.com}
}
\maketitle
\linespread{1.0}\selectfont
\begin{abstract}
An incorrect feature transformation can leave a forecasting service running while its error propagates through correct operators. SkewGuard ranks operators by the overlap between their declared dependencies and discrepant final feature columns. It then checks candidates against a trusted reference on their actual serving inputs. Unlogged values require replay of deployed code on its original snapshot and state; a check remains unverified when that evidence is unavailable. On one electricity-demand series, we test 150 controlled scenarios and assess forecasting effects with two fixed predictors; validation and testing share the graph and mutations. Four allowed checks verify all 120 single-fault roots, compared with 100 for both residual-ranked verification and lineage-topological scanning. At budget ten, mean total executions are 13.33 for SkewGuard, 15.29 for residual-ranked verification, and 11.00 for first-divergence verification with full logging. No two-fault case is completely localized within four checks. The ordering reduces work for the tested single faults under sparse logging, but offers no low-budget advantage for complete diagnosis of the tested fault pairs.
\end{abstract}

\section{Introduction}
Consider a demand forecaster that combines recent observations, rolling averages, and an hour-of-week profile. A configuration error replaces its 24-hour mean with a 6-hour mean. The feature retains its type, shape, and finite values, so the service keeps returning predictions. Hidden dependencies make errors of this kind difficult to trace \tail{through a machine learning system~\cite{debt}.}

The diagnostic question is which operation introduced the error. Data validation can flag anomalous inputs or training--serving differences~\cite{validation}; locating the responsible operator requires a separate check. A wrong history selector changes the inputs to an imputer, two statistics branches, a scaler, and the final interactions. Each output may differ from a healthy run even when all downstream operators behave correctly. Comparing those outputs with a healthy run therefore suggests several repair targets for one upstream error.

Logging every intermediate makes the first divergence visible, at the cost of retaining those values. The Model Intermediate Store and Query Engine (MISTIQUE) studies this storage--recomputation choice for model diagnosis~\cite{mistique}. Here the logging policy stays fixed. Diagnosis selects operators to inspect, recovers their actual inputs, and compares each operator with its reference on those inputs to check for a local discrepancy.

\begin{figure*}[t]
\centering
\includegraphics[width=\textwidth]{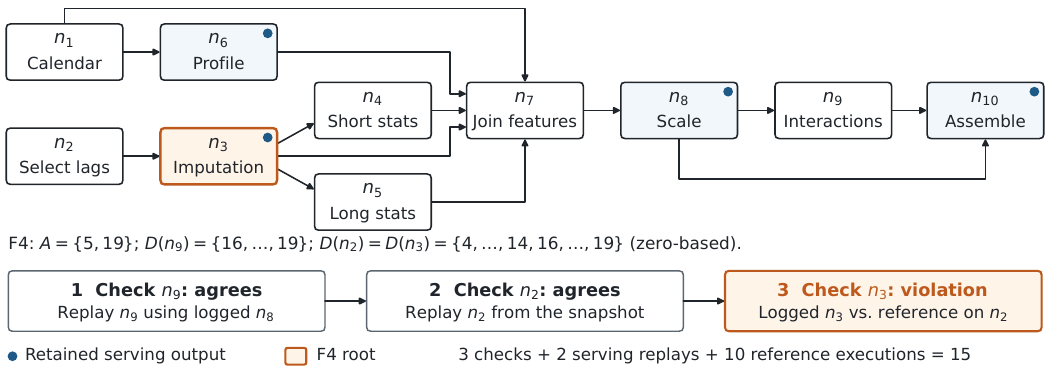}
\caption{Ten-operator forecasting pipeline and an observed F4 diagnosis. Blue dots mark retained serving outputs; the orange node is the faulty imputer. The interaction and history-selection checks agree with their references on actual serving inputs before the imputation check verifies a local discrepancy.}
\label{fig:pipeline}
\end{figure*}

\sg{} uses column dependencies to prioritize these checks under sparse logging. Ranking chooses what to inspect; local verification tests whether an operator behaved as intended on its actual serving inputs. We compare candidate orders under the same logs and replay access, charging reference execution and serving reconstruction. The comparison also includes the static order's failure on combined faults. Figure~\ref{fig:pipeline} shows the study graph and one diagnosis trace.

\section{Diagnostic Model and Method}
\subsection{Inputs, Reference, and Serving Evidence}
Let a deterministic feature pipeline be a directed acyclic graph $G=(\nodes,E)$ producing a final feature matrix $F$, called the endpoint. For request batch $x$, operator $v$ has a reference implementation $g_v^R$, actual serving output $z_v^S$, and actual serving-parent values $u_v^S$. The reference specifies the intended configuration and training-fitted parameters. TensorFlow Extended (TFX) integrates validation with serving~\cite{tfx}. Here an immutable raw snapshot, common request keys, and one evaluation boundary align the paired executions.

The diagnostic procedure receives the graph, declared column lineage, endpoint, frozen tie costs, retained values, and optional serving replay. Column lineage lists the final features that depend on each operator. Faithful serving replay means rerunning the deployed executable on its original raw snapshot and state to recover an unlogged serving value. The replay callable exposes values only; request-dependent masks stay inside the executable. Fault identities, fault count, predictions, and future targets go only to the evaluator. We trust raw-input semantics and the reference; shape and request-count changes are excluded.

\subsection{Endpoint Check and Candidate Ordering}
The reference execution yields $F^R$. We compare it with the serving endpoint $F^S$ using the finite-value predicate:
\begin{equation}
\close(a,b) \iff |a-b|\leq 10^{-8}+10^{-5}|b|.
\label{eq:tolerance}
\end{equation}
Here $a$ is observed and $b$ is reference. Matching missing values and same-sign infinities agree; other nonfinite changes differ. Let $\anom$ contain columns that differ on any request. An empty set ends diagnosis without an alert.

For each operator, $\desc(v)$ contains the final columns that depend on it. A candidate is eligible when $\desc(v)\cap\anom\ne\emptyset$. We \tail{rank them by this score:}
\begin{equation}
J(v)=\frac{|\desc(v)\cap\anom|}{|\desc(v)\cup\anom|}.
\label{eq:jaccard}
\end{equation}
Candidates with larger scores are checked first; ties follow saved clean execution cost, then topological order. Similarity-based localization is established~\cite{similarity}; here Jaccard compares dependency and discrepancy sets. The ordering uses \tail{neither model outputs nor error magnitudes.}

A wrong long-window mean changes a small group of endpoint columns, ranking its producer ahead of the full-vector assembler. History selection and imputation have the same descendants and need local checks to distinguish them. The order stays fixed after each check, \tail{limiting search when faults~interact.}

The lineage map is configured before diagnosis and must reflect the deployed graph. It narrows the search but does not itself identify an implementation error.

\subsection{Local Verification and Stopping Rules}
A candidate is verified when its serving output differs from the reference applied \tail{to its actual serving parents:}
\begin{equation}
V(v)=\mathbf{1}\!\left[z_v^S\not\approx g_v^R(x,u_v^S)\right].
\label{eq:verify}
\end{equation}
Here $\approx$ applies (\ref{eq:tolerance}) elementwise. Logs, cached values, or deployed-code replay supply the actual parents and output. If any required value is unavailable, the check abstains by returning \texttt{UNKNOWN}. This consumes one attempt but no local reference evaluation. Completed reconstructions are cached and charged once, even if a later step returns \texttt{UNKNOWN}. Using healthy parent values instead would test a different execution.

A correct downstream operator can yield $V(v)=0$ even when upstream corruption makes its output differ from the healthy path. The reference supplies the test oracle~\cite{oracle}. A positive check establishes a discrepancy on the captured inputs; other faults may remain after replacement.

\begin{algorithm}[t]
\caption{Diagnosis by the first verified operator}
\label{alg:diagnosis}
\begin{algorithmic}[1]
\Require Snapshot $x$, reference graph $G^R$, endpoint $F^S$, lineage $\desc$, frozen tie order $\tau$, retained values $O$, optional deployed-code replay $P$, attempt budget $B$
\State Execute $G^R(x)$; compare with $F^S$ to obtain $\anom$
\If{$\anom=\emptyset$} \State \Return no alert \EndIf
\State Rank eligible operators by (\ref{eq:jaccard}), then $\tau$
\For{the first $B$ candidates $v$}
  \State Obtain $z_v^S,u_v^S$ from $O$, cache, or $P$
  \If{required evidence is unavailable}
    \State Record \texttt{UNKNOWN}; \textbf{continue} to next candidate
  \EndIf
  \State Evaluate $g_v^R(x,u_v^S)$; charge the execution
  \If{$V(v)=1$} \State \Return verified operator $v$ \EndIf
\EndFor
\State \Return alert with no verified operator
\end{algorithmic}
\end{algorithm}

Algorithm \ref{alg:diagnosis} stops at the first verified operator or its attempt limit. For the two-fault analysis, a separate policy enumerates candidates to that limit without early stopping. Each policy runs on every case before scoring selects the relevant subset; neither knows the fault count.

\subsection{Work Accounting and Identifiability}
Stored intermediates can replace some reconstruction work, as in MISTIQUE~\cite{mistique}. Our accounting includes the common reference pass as well as subsequent work. For the ten-operator case study in Section~\ref{sec:case}, with $R$ serving reconstructions and $L$ local reference evaluations, we count total diagnostic work:
\begin{equation}
C=10+R+L.
\label{eq:cost}
\end{equation}
Four allowed checks therefore permit more than four executions. Full logging needs eleven executions when its first divergence passes one local check, \tail{including the ten-execution reference~pass.}

For $p$ final columns and $m$ operators, set comparisons take $O(mp)$ work and sorting takes $O(m\log m)$. Cached serving reconstructions are charged once; local reference checks remain separate executions. The cost tie breaker ignores shared reconstruction, giving no \tail{guarantee of minimum replay work.}

Sparse logs can leave two roots indistinguishable. Suppose history selection precedes imputation and no values are missing. Introducing the same perturbation at either node gives identical logged values after imputation. Downstream observations cannot distinguish these executions; replay supplies the missing evidence. Tolerance may also hide a small local error that grows downstream, while cancelling errors can \tail{escape the endpoint check entirely.}

\section{Electricity-Demand Case Study}
\label{sec:case}
\subsection{Data and Frozen Forecasting Models}
We use the unchanged 3,600-row statsmodels v0.14.6 fixture \texttt{mstl\_elec\_vic.csv}~\cite{fixture}, spanning 1 January--29 May 2012. Its versioned documentation identifies a single hourly Victoria electricity-demand series~\cite{mstldoc}. Demand values and all error measures retain the fixture's original numerical units.

Three auxiliary channels are causal trailing means over 6, 24, and 168 hours of that same series, not independent sensors or weather data. The input adapter is trusted and lies outside the mutated graph. A request at time $t$ uses observations through $t-1$, the known calendar, and a 192-hour history of the four adapted channels. The trailing means can depend on earlier raw observations. We assume measurements are available by the next hourly request; release delays and \tail{daylight-saving behavior are not modeled.}

The first 2,160 hours are training data, followed by 720 validation and 720 test hours. The 192-hour warm-up leaves 1,968 training examples. Imputation and scaling are fitted on training data. Each training profile excludes its own and later targets; validation and test profiles are frozen at the training boundary. Evaluation makes rolling one-step \tail{forecasts using only earlier observations.}

Two frozen scikit-learn predictors~\cite{sklearn} provide application context: histogram gradient boosting (HGBT) and ridge regression. HGBT uses 100 iterations, at most 15 leaves, learning rate 0.1, regularization 0.1, no early stopping, and seed 2026. Ridge uses penalty 1.0. Negative predictions are clipped to zero. Both models remain fixed throughout test evaluation.

\subsection{Feature Graph and Fault Scenarios}
The ten-operator graph in Fig.~\ref{fig:pipeline} produces twenty final features. A join combines calendar values, imputed lags, short- and long-window statistics, and a seasonal profile; scaling and interactions then produce the endpoint. Titian traces records through transformations~\cite{titian}; our declared column dependencies identify the final features each operator can affect.

The companion reproducibility archive records the twenty feature definitions, $\desc(v)$, frozen costs, and per-case candidate and execution ledgers.

\begin{table}[t]
\caption{Six fixed mutations, each evaluated in twenty single-fault cases.}
\label{tab:faults}
\centering\footnotesize
\begin{tabular}{@{}llp{0.64\columnwidth}@{}}
\toprule
Fault & Root & Change to serving computation \\
\midrule
F1 & $n_1$ & Shift calendar encoding by three hours. \\
F2 & $n_2$ & Use lag two instead of the most recent target lag. \\
F3 & $n_5$ & Use a 6-hour mean instead of the 24-hour mean. \\
F4 & $n_3$ & Use zero instead of the median fallback after bounded past-value filling. \\
F5 & $n_8$ & Use scaling statistics from the earlier half of training. \\
F6 & $n_6$ & Shift the hour-of-week profile key by three. \\
\bottomrule
\end{tabular}
\end{table}

The mutations in Table \ref{tab:faults} test executable operators, within a narrower scope than the production-readiness concerns organized by the Machine Learning (ML) Test Score~\cite{mltest}. F4 sets the first four lags of auxiliary channel 1 to missing on exposed requests in both paths. The imputer borrows an original value at most three hours older, then uses a training median; F4 replaces only that fallback with zero. Ten missing-input controls apply this pattern to all 24 \tail{requests without changing the imputer.}

Window $w\in\{0,\ldots,9\}$ starts at zero-based row $\lfloor2880+696w/9\rfloor$ and contains 24 requests. For fault Fj, NumPy's default generator uses seed $20260929+1000w+j-1$; the first 3 or 12 entries of one permutation define nested exposures. Six faults at both levels yield 120 single-fault cases. Ten ordinary and ten missing-input controls add twenty cases. Windows 0--4 use pair F1+F5 ($n_1,n_8$); windows 5--9 use F2+F6 ($n_2,n_6$). Pair seed $20260929+1000w+200$ selects the same 12 requests for both faults. The reproducibility archive records every date, request key, and mask. Repeated faults and overlapping histories \tail{limit the independence of these cases.}

\subsection{Comparisons, Budgets, and Measurements}
Deequ-style constraints check data quality at scale~\cite{deequ}. Here we compare operator-check orderings after an endpoint discrepancy, keeping the verifier, logs at $n_3,n_6,n_8,n_{10}$, and serving-replay access fixed. Topological scanning visits graph order; lineage-topological scanning filters out operators unrelated to discrepant columns; \sg{} applies (\ref{eq:jaccard}). Budgets are 1, 2, 4, and 10 attempts. Sparse exhaustive verification is a high-work reference. Full logging locally checks the first global divergence and certifies it only if that check succeeds.

Single-fault success requires verification of the injected operator; inactive and abstaining cases remain in the denominator. For two faults, we distinguish any correct root from complete pair recovery. We also count healthy alerts and false verifications. Work includes reference generation, serving reconstruction, and local checks. Intermediate arrays and shared snapshots are counted separately as uncompressed payloads. Indexing, compression, deduplication, metadata, and production storage \tail{overhead are outside that measure.}

We also evaluate residual-ranked verification. It computes each cell's $|a-b|/(10^{-8}+10^{-5}|b|)$, replaces undefined or positive-infinite results by $10^{12}$, and zeros tolerance-matching cells before averaging over requests. Each eligible operator receives the mean over its descendant columns; ties follow topological order. This existing residual ranking now enters the same local verifier, replay cache, budgets and first-verification stopping rule. Rank-only controls additionally report candidate positions without claiming verified localization.

A local lock recorded the code, data, models, and calibration before the original test run, without external preregistration. Validation and testing use the same graph and mutations; only time data are held out. Scoring follows diagnosis, receiving fault truth and labels that cannot influence candidate selection. The residual-verification comparison is a post-review extension on these already opened cases, with no new fitting, tuning or cases. Its runner reproduces 1,800 original diagnostic records and matches the original residual candidate order in all 600 case--budget runs; it does not create a new holdout.

\section{Results}
\subsection{Single-Fault Localization and Diagnostic Work}
\begin{figure}[t]
\centering
\includegraphics[width=\columnwidth]{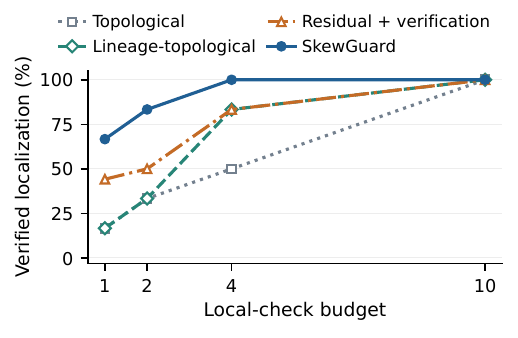}
\caption{Verified localization on 120 test single-fault cases under equal sparse evidence. Lines connect four measured check budgets.}
\label{fig:budget}
\end{figure}

Figure~\ref{fig:budget} compares verified localization. At budgets 1, 2, 4 and 10, \sg{} locates 80, 100, 120 and 120 of the 120 single-fault roots. Residual-ranked verification reaches 53, 60, 100 and 120; lineage-topological scanning reaches 20, 40, 100 and 120; topological scanning reaches 20, 40, 60 and 120. For \sg{}, F1, F2, F3 and F6 rank first, F5 second and F4 third.

All single-fault injections trigger the endpoint check. None of the twenty aligned healthy controls raises an alert, and no local check verifies a nonviolating operator. The full constructed suite remains in the analysis, including mutations that \tail{happen to reduce forecast error.}

\begin{figure}[t]
\centering
\includegraphics[width=\columnwidth]{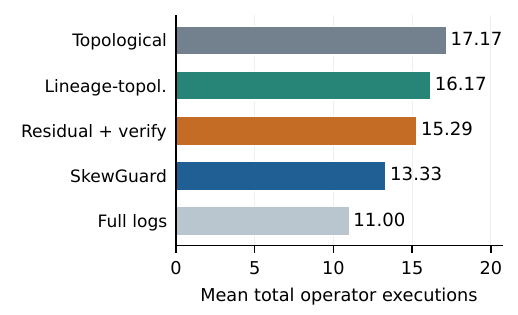}
\caption{Mean total executions at budget ten, with successful localization for every displayed method. Full logging supplies more evidence; all counts include the ten reference executions.}
\label{fig:work}
\end{figure}

At budget ten, every displayed ordering locates all 120 roots and stops at the first verification. Mean total executions are \TWork{} for topological scanning, \LTWork{} for lineage-topological scanning, 15.29 for residual-ranked verification, and \SGWork{} for \sg{} (Fig.~\ref{fig:work}). \sg{} reduces counted work by 12.8\% against residual-ranked verification and \WorkReduction\% against lineage-topological scanning, including the common reference pass. Full logging needs only \FullWork{} executions; sparse exhaustive verification needs 26.00. These are execution counts, not measured elapsed-time savings.

Sparse intermediates occupy 154,560 bytes per 24-request batch, compared with 307,776 for full logs. Adding the shared 147,648-byte input snapshot gives 302,208 and 455,424 bytes. These uncompressed array counts omit storage optimizations studied in MISTIQUE~\cite{mistique}. They describe retained values in this representation, rather than deployed \tail{disk usage or network~traffic.}

For \sg{} and each scan, localization and work curves are invariant across all ten windows. Paired window-bootstrap intervals comparing \sg{} with each scan therefore collapse. Residual orders vary with request values. These repeated signatures do not support generalization or significance claims; additional dates would not test unseen~faults.

\subsection{Candidate Ranking and Local Evidence}
\begin{table}[t]
\caption{Candidate ranking on the same 120 single-fault cases. No verification success is implied by a top-three hit.}
\label{tab:ranking}
\centering\footnotesize
\begin{tabular}{@{}lrr@{}}
\toprule
Ordering & Top-three hits & Mean reciprocal rank \\
\midrule
Topological & 60/120 & 0.388 \\
Lineage-topological & 60/120 & 0.410 \\
Residual-magnitude only & 75/120 & 0.591 \\
Lineage-compatibility only & 120/120 & 0.806 \\
\bottomrule
\end{tabular}
\end{table}
Before verification, lineage compatibility places every root among the first three candidates, giving mean reciprocal rank 0.806 (Table \ref{tab:ranking}). Residual magnitude gives 75/120 top-three hits and mean reciprocal rank 0.591; topological order gives 60/120 hits. The reproducibility archive provides the six signature rows, column sets, and tie costs needed to reconstruct these orders.

The lineage-only control returns the same list as \sg{}, but local checks identify discrepancies on the captured serving inputs. In the F4 trace in Fig.~\ref{fig:pipeline}, endpoint columns 5 and 19 differ (zero-based). The interaction node $n_9$ and history selector $n_2$ agree with their references on actual serving inputs; the imputer $n_3$ does not. Three checks and two serving replays, plus the ten-execution reference pass, cost fifteen executions. In F5 cases, $n_{10}$ similarly agrees before $n_8$ is verified. A high rank alone cannot distinguish these local errors from propagated~differences.

\subsection{Logging Coverage and Abstention}
\begin{table}[t]
\caption{Evidence coverage on twelve reused first-window cases at budget four. Every row keeps SkewGuard's order and first-verification stopping. Work counts mean total executions; bytes count retained intermediate arrays.}
\label{tab:coverage}
\centering\footnotesize
\begin{tabular}{@{}p{0.43\columnwidth}rrr@{}}
\toprule
Retained values / replay & Located & Work & Bytes \\
\midrule
All nodes / not needed & 12/12 & 11.50 & 307,776 \\
Four nodes / available & 12/12 & 13.33 & 154,560 \\
Endpoint / available & 12/12 & 15.67 & 3,840 \\
Endpoint / unavailable & 0/12 & 10.00 & 3,840 \\
\bottomrule
\end{tabular}
\end{table}

Removing logs increases reconstruction while preserving \sg{}'s order (Table \ref{tab:coverage}). With every node logged, 1.50 local checks plus ten reference executions give 11.50 total executions. Figure \ref{fig:work} instead selects the first global divergence and needs 11.00. Sparse and endpoint-only logs require more reconstruction. Without replay, all endpoint-only checks abstain: the ten reference executions cannot \tail{recover the actual serving~inputs.}

\subsection{Forecasting Effects and Controlled Restoration}
\begin{table}[t]
\caption{Clean test error over 720 hours and mean fault-induced error change over 120 single-fault cases. Both use the dataset's original numerical units. Worse/better counts cases; previous-hour/day forecasts are task references.}
\label{tab:forecast}
\centering\footnotesize
\begin{tabular}{@{}lrrr@{}}
\toprule
Predictor & \shortstack[r]{Clean test\\MAE} & \shortstack[r]{Mean case\\$\Delta$MAE} & \shortstack[r]{Cases\\worse / better} \\
\midrule
HGBT & 289.623 & $+28.907$ & 79 / 41 \\
Ridge & 324.360 & $+62.080$ & 87 / 33 \\
Previous hour & 437.533 & --- & --- \\
Previous day & 661.624 & --- & --- \\
\bottomrule
\end{tabular}
\end{table}

Clean test mean absolute error (MAE) covers all 720 test hours. For case $c$, $S_c$ contains all 24 requests, including unexposed ones. With the predictor and nonnegative clipping rule fixed, the per-case change is
\begin{equation}
\Delta_c=\frac{1}{24}\sum_{t\in S_c}\left(\lvert y_t-\hat y^{\mathrm{fault}}_{c,t}\rvert-\lvert y_t-\hat y^{\mathrm{ref}}_{c,t}\rvert\right).
\label{eq:delta}
\end{equation}
Both predictions use the same case snapshot, including F4's missing inputs. Table \ref{tab:forecast} averages $\Delta_c$ equally across the 120 single-fault cases. Thus the change is measured on paired 24-request batches, while the clean test MAE covers all 720 test hours. Positive changes mean worse forecasts; $|\Delta_c|\leq10^{-10}$ counts as a tie. No ties occur. All 41 HGBT and 33 ridge cases with accidental improvements remain in the analysis.

For the three original orderings, after diagnosis at budget four we replace only verified operators with reference code. A separate feature comparison confirms full restoration in 120/120 cases for \sg{}, 100/120 for lineage-topological, and 60/120 for topological scanning. The diagnosed node selects the replacement, without access to the scorer's fault labels. Restoring intended features can remove an accidental forecasting improvement.

\subsection{Complete Diagnosis with Two Faults}
\begin{figure}[t]
\centering
\includegraphics[width=\columnwidth]{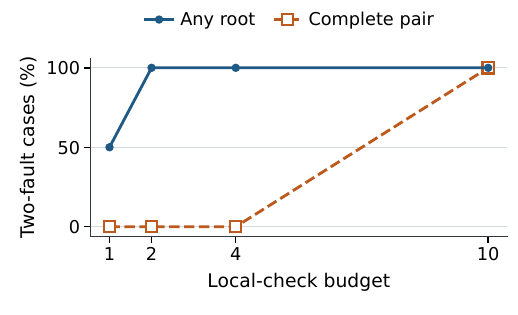}
\caption{Ten two-fault cases under fixed-budget enumeration with SkewGuard. Finding any root and recovering the complete pair are distinct outcomes. Lines connect sampled budgets only.}
\label{fig:double}
\end{figure}

The two-fault analysis retains the three original sparse orderings. Finding one fault does not complete diagnosis of a pair. Under fixed-budget enumeration, \sg{} finds one root in all ten cases by budget two, but no complete pair by budget four (Fig. \ref{fig:double}). Those four checks cost twenty executions; either scan reaches the same partial result with seventeen. At budget ten, these three sparse methods recover both roots in twenty-six executions, compared with twenty for full-log exhaustive verification. The static order therefore offers no low-budget advantage for complete recovery of these pairs.

\section{Related Work}
\subsection{From Data Alarms to Executable Checks}
Data X-Ray groups erroneous records by shared properties~\cite{xray}, while feature-importance triage ranks suspicious inputs for expert inspection~\cite{xai}. Both supply clues at the data level. An operator check asks whether the implementation followed its reference on the inputs received during serving. \sg{} requires both that reference and the actual \tail{inputs to answer this question.}

Titian traces records through Spark~\cite{titian}; BigDebug supports selective intermediate inspection~\cite{bigdebug}. \sg{} uses declared column dependencies to order checks without collecting full record provenance. Verification still needs each candidate's actual serving inputs. All four evaluated orderings share the same verifier and replay access.

\subsection{Provenance, Oracles, and Pipeline Variants}
BigSift already combines provenance and oracle-driven search to isolate failure-inducing input subsets~\cite{bigsift}. \sg{} fixes one captured execution and tests operators on their actual serving parents. Our contribution is the operator-checking procedure under sparse evidence and its bounded~evaluation. 

mlwhatif optimizes data-centric pipeline variants~\cite{mlwhatif}; BugDoc varies configurations to investigate failures~\cite{bugdoc}. Our restoration experiment replaces verified operators with reference code available before diagnosis. It neither searches configurations nor generates repairs.

\balance
\section{Discussion and Conclusion}
Diagnosis could run asynchronously on sampled request batches. Each batch needs retained request keys and raw snapshots, versioned serving and reference code, matching lineage, and captured state for deterministic replay. A check abstains if required evidence cannot be recovered. For $k$ batches of 24 requests, counted work is $10k+\sum_{i=1}^{k}(R_i+L_i)$ operator executions. Sampling cadence and retention windows must be chosen together so that evidence survives until diagnosis. Reference ownership and access permissions remain prerequisites. These counts do not determine production cadence, runtime, or operating~costs.

Lineage affects selection as well as ranking. Missing dependencies can exclude a true root; extra dependencies can change scores or create ties. Operators with identical descendants receive identical scores, leaving the tie rules to determine their order. Branching and reconvergence can also change reconstruction reuse. The tolerance in (\ref{eq:tolerance}) affects both alerting and verification: loosening it can hide discrepancies, whereas tightening it can flag benign numerical variation. These sensitivities remain unmeasured.

Static ordering ignores previous check outcomes. Re-scoring after a verified repair could help with interacting faults, but overlapping effects make it unreliable to remove columns solely because one root was verified. Any adaptive variant needs separate evaluation and must charge its additional executions.

The evidence covers one series, one graph and six repeated single-fault signatures, plus two selected fault pairs. It does not establish transfer to new topologies or fault mechanisms, or robustness to shared reference bugs, shape changes, unreplayable state, and cancelling errors.

Within this fixed suite, local checks distinguish root discrepancies from propagation, and lineage ordering reduces single-fault work under sparse logs. Full logging needs fewer executions; complete two-fault recovery remains poor at low~budgets.

\section*{Acknowledgment}
The authors used ChatGPT (OpenAI) for English-language polishing and manuscript formatting, visual refinement of figures and tables, and debugging of experimental code. The authors are responsible for the research decisions, final manuscript, code, results, and conclusions.

\end{document}